\documentclass{article}

\usepackage{microtype}
\usepackage{graphicx}
\usepackage{subcaption}
\usepackage{booktabs} 
\usepackage{multirow}

\usepackage{hyperref}

\usepackage[preprint]{icml2027}

\usepackage{amsmath}
\usepackage{amssymb}
\usepackage{mathtools}
\usepackage{amsthm}

\usepackage[capitalize,noabbrev]{cleveref}

\theoremstyle{plain}

\theoremstyle{definition}

\theoremstyle{remark}

\usepackage[textsize=tiny]{todonotes}

\icmltitlerunning{Thinking is Talking: Looped Transformers Natively Support Latent Communication}

\begin{document}

\twocolumn[
    \icmltitle{Thinking is Talking: \\Looped Transformers Natively Support Latent Communication}

    \begin{icmlauthorlist}
        \icmlauthor{Jiaheng Chen}{inst1}
    \end{icmlauthorlist}

    \icmlaffiliation{inst1}{Harbin Institute of Technology, Shenzhen, China}

    \icmlcorrespondingauthor{Jiaheng Chen}{jiac41752@gmail.com}

    \icmlkeywords{
        Looped Transformers,
        Latent Communication,
        Recurrent Computation,
        Multi-Agent Systems
    }

    \vskip 0.3in
]



\printAffiliationsAndNotice{}  

\begin{abstract}
Latent communication enables language models to exchange internal representations without natural language as an intermediary.
In looped Transformers, the output of a computational module can serve as its own input in the next iteration.
Since this output can be processed by the module itself, it should likewise be consumable by another instance of the same module.
This observation motivates \emph{Native Latent Communication}, which repurposes recurrent computation interfaces for direct state exchange without additional training, alignment, or text generation.
Experiments demonstrate that directly recurrent models achieve accuracy comparable to full-text communication and exhibit broad cross-depth compatibility, in contrast to conventional Transformers.
Further experiments reveal a relationship between recurrent interface design and communication capability. Remarkably, native communication can improve overall reasoning accuracy while generating fewer tokens than single-model reasoning. These findings suggest that latent communication can be an intrinsic capability of recurrent architectures.
\end{abstract}

\section{Introduction}

Large language models compute in continuous, high-dimensional representation spaces but typically communicate through discrete text, requiring internal representations to be decoded and re-encoded.
Latent communication bypasses this conversion by directly exchanging representations.
While prior work seeks to establish such interfaces
\cite{ramesh2025activation,fu2026c2c,du2025interlat,peng2026statebridge}, looped Transformers raise a different question: \emph{What if looped Transformers already possess such an interface?}

Unlike conventional Transformers with depth-specific modules, looped Transformers iteratively refine latent states using a shared module
\cite{dehghani2019universal,zhu2025ouro}.
In directly recurrent architectures, the output of a computational module serves as its own input in the next iteration.
Since this output can be processed by the module itself, it should likewise be consumable by another instance of the same module.
The interface underlying recurrent computation may thus provide a native interface for inter-instance communication.

Communication is thus a natural extension of recurrent computation. Since the same module consumes states from different iterations, instances may communicate across depths through a common interface.

We investigate native latent communication in pretrained looped Transformers by directly transferring recurrent states between instances with identical frozen weights, without additional training, alignment, or text generation for communication.

Across symbolic and natural-language tasks, directly recurrent models achieve communication accuracy comparable to full-text communication and exhibit broad cross-depth compatibility, unlike the model- and task-dependent compatibility of conventional Transformers. We replicate this phenomenon across independent models and relate it to recurrent interface design.
Remarkably, native communication can improve overall reasoning accuracy while generating fewer tokens than single-model reasoning, and offers a better performance–-efficiency trade-off than existing collaboration methods. Code is available on
\href{https://github.com/llisnotavailable/Thinking-is-Talking}{GitHub}.

Our main contributions are as follows:
\begin{itemize}
    \item \textbf{Native latent communication.}
    We uncover native inter-instance communication in pretrained looped Transformers without additional training or alignment.

    \item \textbf{Computation-depth robustness.}
    We demonstrate broad compatibility across recurrent depths, enabling collaboration under independently allocated computation budgets.

    \item \textbf{Architectural properties of native communication.}
    We characterize the relationship between recurrent interface design and native communication capability.

    \item \textbf{Efficient collaborative reasoning.}
    We demonstrate that native communication can improve reasoning performance without increasing total token generation.
\end{itemize}

\section{Related Work}
\label{sec:related_work}

\paragraph{Looped Transformers and latent reasoning.}
Universal Transformers introduced recurrence with input-dependent depth
\cite{dehghani2019universal}.
Huginn \cite{geiping2025recurrent},
Ouro \cite{zhu2025ouro},
OrbitLM \cite{marchenko2026closing},
and Dory \cite{fishman2026dory}, scale latent reasoning through recurrence, while continuous reasoning reuses hidden states as input embeddings
\cite{hao2025coconut}.
Recent work examines recurrence topology, input injection, and state dynamics
\cite{huang2026topology,olszowiec2026monitoring}.

\paragraph{Latent communication.}
C2C learns cross-model KV cache fusion
\cite{fu2026c2c}, while Interlat trains hidden-state communication \cite{du2025interlat}.
LatentMAS uses latent reasoning and shared KV memory \cite{zou2026latentmas},
while StateBridge aligns states to the receiver’s embedding space
\cite{peng2026statebridge}.
Other work compresses messages through layer selection or receiver conditioning
\cite{zhang2026kite,rossi2026cacheback}.
LatentCommBench evaluates private-evidence transfer and message use
\cite{tao2026latentcommbench}.
Activation Communication requires empirical search for compatible layers \cite{ramesh2025activation}.
We instead directly reuse native recurrent interfaces for communication.

\paragraph{Representation compatibility and reuse.}
Model stitching assesses functional compatibility via learned transformations
\cite{lenc2015equivalence,bansal2021stitching},
complementing representation similarity measures
\cite{kornblith2019similarity}.
We examine direct functional compatibility across recurrent depths.

%
\begin{figure*}[t]
    \centering
    \includegraphics[width=0.78\textwidth]
        {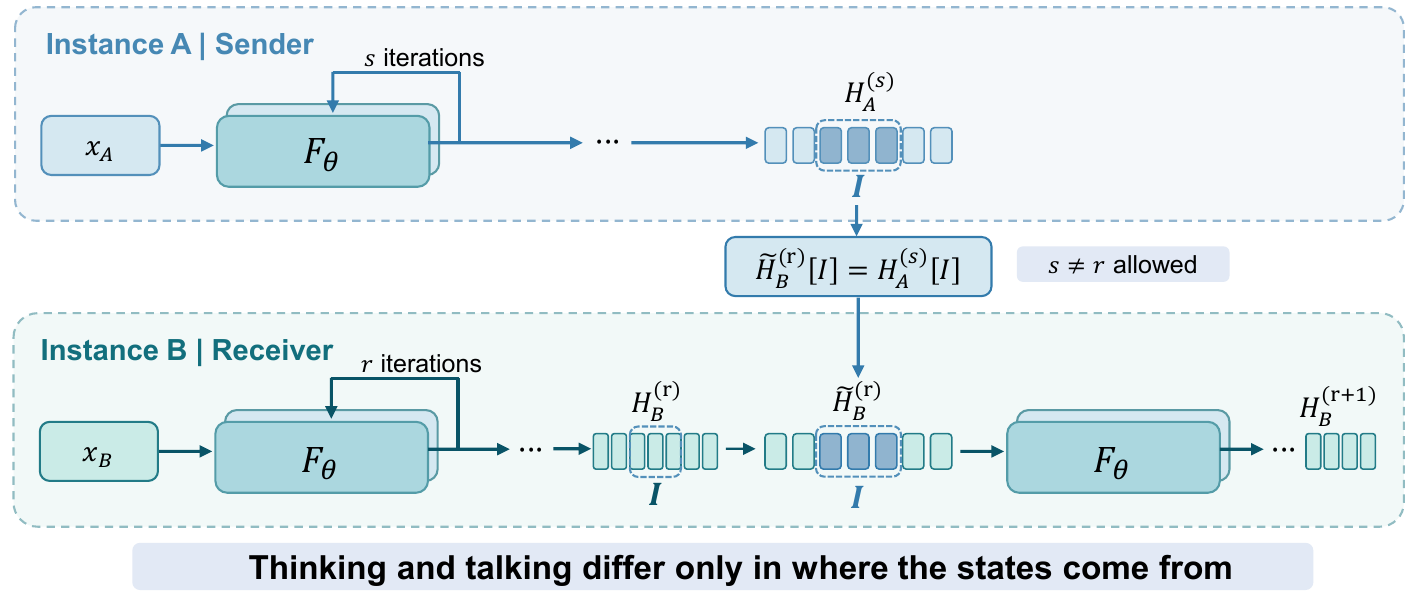}
    \vspace{-6pt}
    \caption{
        Native latent communication. The same recurrent interface supports intra-instance computation and inter-instance state transfer.
    }
    \label{fig:native_communication}
    \vspace{-8pt}
\end{figure*}

\section{Native Latent Communication}
\label{sec:native_communication}

\subsection{Recurrent Computation as a Communication Interface}

Let $H^{(\ell)} \in \mathbb{R}^{n \times d}$ denote hidden states of sequence length $n$ and hidden dimension $d$. Conventional Transformers use depth-specific modules:
\begin{equation}
    H^{(\ell+1)} = F_{\theta_\ell}(H^{(\ell)}).
\end{equation}
In contrast, a directly recurrent Transformer repeatedly
applies a shared computational module:
\begin{equation}
    H^{(t+1)} = F_\theta(H^{(t)}),
    \label{eq:recurrence}
\end{equation}
where $t$ denotes the recurrence step and $F_\theta$ includes
the model's native boundary normalization, when applicable.

Recurrence establishes a common input–output interface shared by independent instances of the same module. We call information exchange through this interface \emph{native latent communication} (NLC).

\subsection{Native State Transfer}
\label{sec:state_transfer}

Let sender $A$ and receiver $B$ share frozen parameters $\theta$ but have separate contexts
$x_A$ and $x_B$. After $s$ iterations, $A$
extracts a latent message from token positions
$\mathcal{I}$:
\begin{equation}
    M_A^{(s)} = H_A^{(s)}[\mathcal{I}].
    \label{eq:latent_message}
\end{equation}

After $r$ independent iterations, $B$ replaces its states at the corresponding reserved positions:
\begin{equation}
    \widetilde{H}_B^{(r)}[i] =
    \begin{cases}
        H_A^{(s)}[i], & i \in \mathcal{I}, \\
        H_B^{(r)}[i], & i \notin \mathcal{I}.
    \end{cases}
    \label{eq:state_transfer}
\end{equation}

$B$ then continues its native computation:
\begin{equation}
    H_B^{(r+1)} =
    F_\theta(\widetilde{H}_B^{(r)}).
    \label{eq:receiver_computation}
\end{equation}

Subsequent iterations jointly process transferred and local states. Communication changes only the state source, requiring no additional training, alignment, or text generation.

\subsection{Communication across Computation Depths}
\label{sec:depth_communication}

Since all recurrence steps share a module, we examine variable sender depths through a fixed receiver interface:
\begin{equation}
    M_A^{(s)} \longrightarrow \widetilde{H}_B^{(r)},
    \qquad s \in \mathcal{S},
    \label{eq:depth_communication}
\end{equation}
where $\mathcal{S}$ denotes the set of sender depths.

Fixing $r$ and subsequent computation isolates robustness to sender depth.

\subsection{Recurrent Interface Designs}
\label{sec:interface_designs}

Recurrent architectures differ in how states re-enter the shared module. We generalize the recurrent update as
\begin{equation}
    H^{(t+1)} =
    F_\theta\bigl(T_a(H^{(t)})\bigr),
    \label{eq:general_recurrence}
\end{equation}
where $T_a$ constructs the recurrent input with an optional fixed anchor $a$. We examine three interface designs.

\paragraph{Direct recurrence.}
In Ouro and OrbitLM
\cite{zhu2025ouro,marchenko2026closing},
the dynamic state directly serves as the input to the
next iteration:
\begin{equation}
    T(H) = H.
\end{equation}

\paragraph{Additive recurrence.}
Dory \cite{fishman2026dory} adds a fixed input anchor to the normalized dynamic state:
\begin{equation}
    T_a(H) = U(H) + a,
\end{equation}
where $U$ denotes the model's native token-wise
$\ell_2$ normalization.

\paragraph{Projective recurrence.}
Huginn \cite{geiping2025recurrent} concatenates and projects the dynamic state and input anchor:
\begin{equation}
    T_a(H) = W[H; a],
\end{equation}
where $[\,\cdot\,;\,\cdot\,]$ denotes concatenation
along the hidden dimension and
$W \in \mathbb{R}^{d \times 2d}$.

%
\begin{figure*}[t]
    \centering
    \includegraphics[width=0.74\textwidth]
        {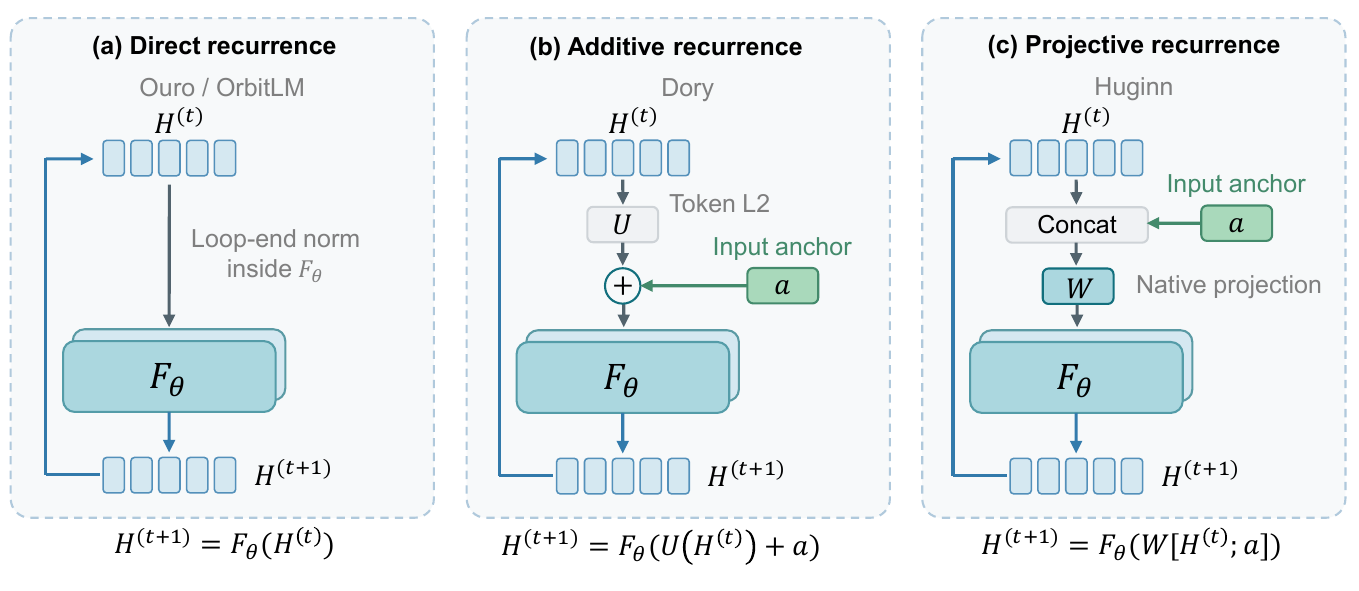}
    \vspace{-10pt}
    \caption{
        Recurrent interface designs. Direct, additive, and projective recurrence differ in how dynamic states re-enter the shared module.
    }
    \label{fig:recurrent_interfaces}
    
    \vspace{-10pt}
\end{figure*}

For anchored architectures, we transfer dynamic states and anchors separately and jointly to characterize how recurrent interface design relates to communication capability.

\section{Experimental Setup}
\label{sec:experimental_setup}

\subsection{Models and Tasks}
\label{sec:models_tasks}

\paragraph{Models.}
We examine five pretrained looped language models spanning three recurrent interface designs and two Qwen3 models \citep{yang2025qwen3} (Table~\ref{tab:model_configs}). 
We extract states at recurrent boundaries for looped models and four equally spaced layer depths for conventional Transformers.

\begin{table}[t]
    \centering
    \caption{Model architectures and communication configurations. Depths denote recurrent iterations for looped models and layers for conventional Transformers.}
    \label{tab:model_configs}
    \small
    \setlength{\tabcolsep}{3pt}
    \begin{tabular}{llccc}
        \toprule
        Model & Interface & Sender & Cut & Total \\
        \midrule
        Ouro-1.4B   & Direct     & 1--4       & 1 & 4  \\
        Ouro-2.6B   & Direct     & 1--4       & 1 & 4  \\
        OrbitLM-1.8B & Direct    & 1--4       & 1 & 4  \\
        Dory-4B     & Additive   & 1--4       & 1 & 2  \\
        Huginn-3.5B & Projective & 8/16/24/32 & 8 & 32 \\
        \midrule
        Qwen3-1.7B  & Non-recur. & 7/14/21/28 & 4 & 28 \\
        Qwen3-4B    & Non-recur. & 9/18/27/36 & 9 & 36 \\
        \bottomrule
    \end{tabular}

    \vspace{-10pt}
\end{table}

\paragraph{Tasks.}
We examine two main task types: controlled symbolic
transfer and natural-language evidence transfer.

\textbf{Controlled information transfer.}
We construct a two-hop mapping task requiring the sender's and receiver's private information to be combined for correct prediction.

\textbf{Natural-language communication.}
We adapt RACE \cite{lai2017race} and MCTest
\cite{richardson2013mctest} into private-evidence communication
tasks. The sender transmits passage representations; only the receiver sees the question and answer choices.

Additional long-context and multi-sender experiments use HotpotQA \cite{yang2018hotpotqa} and
QASPER \cite{dasigi2021qasper} (see Appendix~\ref{app:open_ended_qa}).

\subsection{Evaluation Protocol}
\label{sec:evaluation_protocol}

We separate task-relevant evidence between instances and evaluate four conditions:

\noindent\textbf{Full Text.}
The receiver directly observes all textual evidence.

\noindent\textbf{No Message.}
The receiver uses only its own context.

\noindent\textbf{Native State.}
The receiver obtains states encoding the corresponding
private evidence.

\noindent\textbf{Shuffled State.}
The receiver obtains states from unrelated evidence
at the same extraction depth and message capacity.

The first two conditions establish reference accuracies; the latter two isolate the contribution of message content under identical computational configurations.

Receiver interfaces are specified by the architecture or selected on development data. In fixed-interface evaluations, only sender depth varies. All pretrained parameters remain frozen. Multiple-choice evidence transfer uses candidate
logits; see Appendix~\ref{app:collaborative_reasoning}
for reasoning evaluation.

\subsection{Evaluation Metrics}
\label{sec:evaluation_metrics}

\paragraph{Communication effectiveness.}
Let $A_s$ and $A_s^{\mathrm{shuf}}$ denote accuracies with correct and shuffled messages at sender depth $s$. We define the
\emph{message gain} as
\begin{equation}
    G_s = A_s - A_s^{\mathrm{shuf}}.
    \label{eq:message_gain}
\end{equation}
Message gain measures functional use of transmitted information under a fixed communication interface.

We define information recovery as
\begin{equation}
    R_s =
    \frac{A_s-A_{\varnothing}}
         {A_{\mathrm{full}}-A_{\varnothing}},
    \label{eq:information_recovery}
\end{equation}
where $A_{\mathrm{full}}$ and $A_{\varnothing}$ are Full Text and No Message accuracies, respectively, with $A_{\mathrm{full}}>A_{\varnothing}$.

Recovery is $1$ at full-text accuracy and $0$ at the no-message baseline.

\paragraph{Depth robustness.}
Over evaluated sender depths $\mathcal{S}$, with $K=|\mathcal{S}|$, we define mean and worst-depth message gains as
\begin{equation}
    \overline{G}
    = \frac{1}{K}\sum_{s\in\mathcal{S}}G_s,
    \qquad
    G_{\min}
    = \min_{s\in\mathcal{S}}G_s.
    \label{eq:depth_effectiveness}
\end{equation}

Cross-depth variation is measured by:
\begin{align}
    \sigma_G
    &= \sqrt{
        \frac{1}{K}
        \sum_{s\in\mathcal{S}}
        (G_s-\overline{G})^2
    },
    \label{eq:depth_std}\\
    \Delta_G
    &= \max_{s\in\mathcal{S}}G_s
       - \min_{s\in\mathcal{S}}G_s.
    \label{eq:depth_range}
\end{align}

High $\overline{G}$ and $G_{\min}$ combined with low $\sigma_G$ and $\Delta_G$ distinguish consistently effective communication from depth-sensitive or uniformly weak communication.

\paragraph{Statistical analysis.}
We estimate $95\%$ confidence intervals using
$2{,}000$ paired cluster-bootstrap resamples, with
receiver-context families, articles, or stories as
the resampling units, depending on the task.
All paired conditions and sender depths share the
same resampling indices.

\begin{figure}[t]
    \centering
    \includegraphics[width=0.82\columnwidth]
        {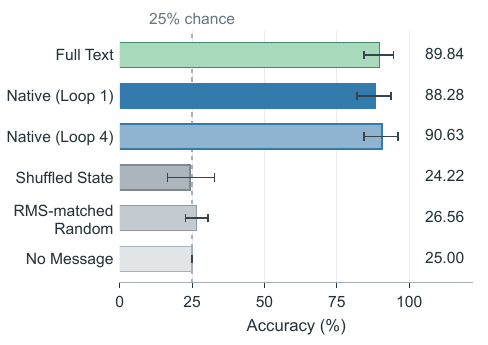}

    \vspace{-8pt}
    
    \caption{
        Controlled information transfer on the two-hop mapping task. Native states combine complementary private information across instances. Error bars indicate $95\%$ confidence intervals.
    }
    \label{fig:controlled_transfer}
    \vspace{-10pt}
\end{figure}

\begin{table*}[t]
    \centering
    \caption{
        Natural-language communication on RACE and MCTest (256 questions per model–task pair). Native and Shuffled accuracies are averaged over four sender depths. Accuracy and recovery in \%, message gain in pp.
    }
    \label{tab:natural_communication}
    \small
    \setlength{\tabcolsep}{6pt}
    \begin{tabular}{llrrrrrr}
        \toprule
        Task & Model
        & Full Text
        & No Message
        & Native
        & Shuffled
        & $\overline{G}$
        & $\overline{R}$ \\
        \midrule
        RACE & Ouro-1.4B
        & 88.28 & 57.81 & 82.32 & 56.05 & 26.27 & 80.45 \\
        & Ouro-2.6B
        & 91.41 & 60.55 & 89.94 & 58.11 & 31.84 & 95.25 \\
        & Qwen3-1.7B
        & 83.98 & 59.38 & 59.28 & 45.51 & 13.77 & -0.40 \\
        & Qwen3-4B
        & 92.19 & 60.55 & 72.75 & 52.34 & 20.41 & 38.58 \\
        \midrule
        MCTest & Ouro-1.4B
        & 95.70 & 41.02 & 92.87 & 40.04 & 52.83 & 94.82 \\
        & Ouro-2.6B
        & 97.66 & 42.58 & 97.56 & 40.33 & 57.23 & 99.82 \\
        & Qwen3-1.7B
        & 91.41 & 40.23 & 61.23 & 36.23 & 25.00 & 41.03 \\
        & Qwen3-4B 
        & 97.66 & 44.92 & 72.56 & 38.09 & 34.47 & 52.41 \\
        \bottomrule
    \end{tabular}

    \vspace{-6pt}
    
\end{table*}

\begin{figure*}[t]
    \centering
    \includegraphics[width=0.92\textwidth]
        {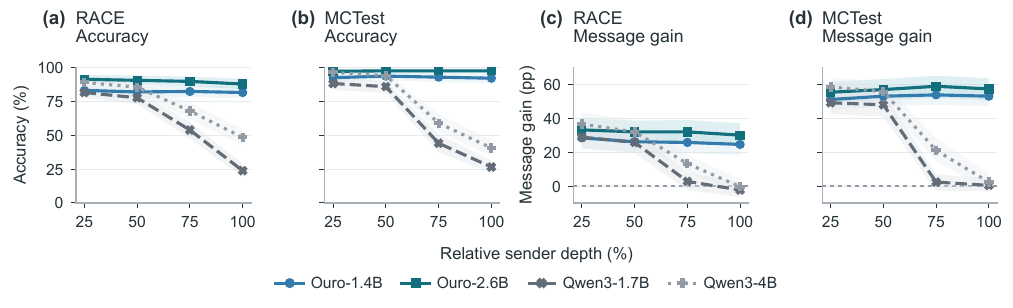}
    \vspace{-8pt}
    \caption{
        Cross-depth communication through fixed receiver interfaces. Directly recurrent models exhibit greater depth robustness than conventional Transformers. Shaded regions indicate $95\%$ confidence
        intervals.
    }
    \label{fig:depth_robustness}
\end{figure*}

\section{Results}
\label{sec:results}

\subsection{Native States Enable Effective Communication}
\label{sec:effective_communication}

\paragraph{Controlled information transfer.}
Figure~\ref{fig:controlled_transfer} shows native communication on the two-hop mapping task, where neither instance alone possesses sufficient information to answer the query.

On 128 held-out queries, Ouro-1.4B achieves $88.28\%$ accuracy after a single sender iteration, close to the full-text accuracy of $89.84\%$.
Shuffled states, RMS-matched random states, and no message all yield near-chance accuracy, with a message gain of $64.06$ percentage points (pp) for native over shuffled states 
($95\%$ CI $[53.13,75.00]$).

Independently intervening on sender and receiver mappings yields counterfactual accuracies of $87.50\%$ and $86.72\%$ , respectively, demonstrating that the receiver combines communicated information with its own context.

\paragraph{Natural-language communication.}
Ouro-2.6B achieves mean communication accuracies of
$89.94\%$ on RACE and $97.56\%$ on MCTest, approaching full-text accuracies of $91.41\%$ and $97.66\%$, respectively (Table~\ref{tab:natural_communication}).
Substantial message gains confirm effective transfer of natural-language evidence.


\subsection{Native Communication Is Robust across Depths}
\label{sec:depth_robustness}

\paragraph{Communication through a fixed interface.}
As shown in Figure~\ref{fig:depth_robustness}, both Ouro models maintain effective communication across all four iterations, unlike the depth-sensitive Qwen models.
On RACE, cross-depth message-gain standard deviations are $1.42$ and
$1.12$~pp for Ouro-1.4B and Ouro-2.6B, versus $13.74$ and $14.87$~pp for Qwen3-1.7B and Qwen3-4B, respectively.

\begin{figure*}[t]
    \centering
    \vspace{-8pt}
    \includegraphics[width=0.8\textwidth]
        {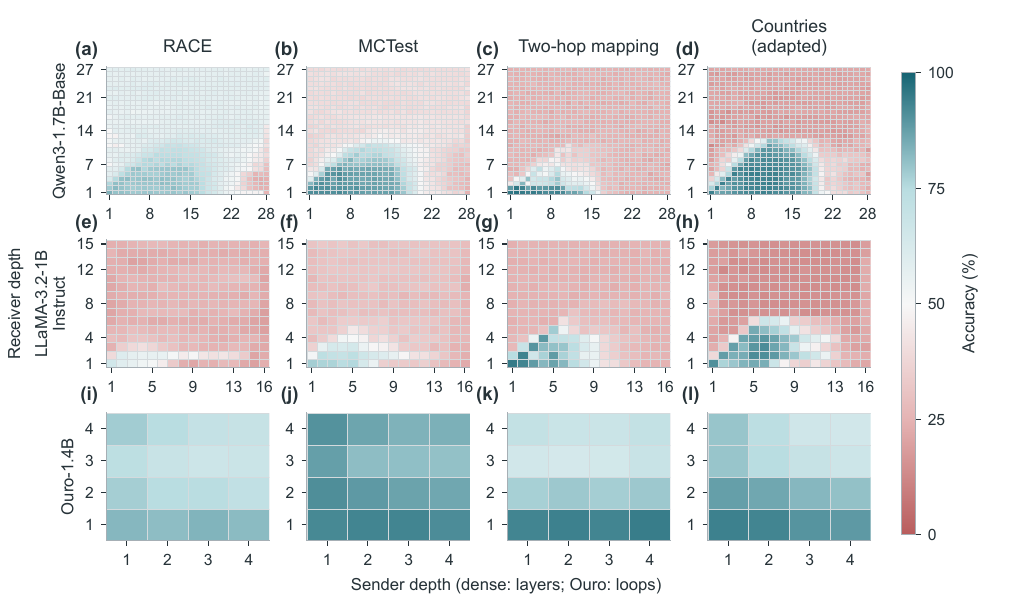}
    \vspace{-8pt}
    \caption{
        Communication compatibility across models,
        tasks, and computation depths.
        Conventional Transformers exhibit localized,
        model- and task-dependent regions of effective
        communication, whereas Ouro exhibits broad
        compatibility across native recurrent boundaries.
        Conventional models retain their total depth; Ouro runs three iterations after injection.
    }
    \label{fig:layer_compatibility}
    \vspace{-4pt}
\end{figure*}

Ouro's final recurrent states remain effective at early receiver boundaries, whereas both Qwen models' message gains approach zero at their final extraction depths. The same pattern holds on MCTest.

\paragraph{Communication interface compatibility.}
Activation Communication \cite{ramesh2025activation}
relies on prior search for effective sender and receiver layers, limiting communication flexibility. To highlight the nativeness of recurrent interfaces, we sweep all valid layer combinations in Qwen3-1.7B and LLaMA-3.2-1B \citep{meta2024llama32} and native recurrent boundaries in Ouro-1.4B across RACE, MCTest, Two-hop Mapping, and Countries.

Figure~\ref{fig:layer_compatibility} reveals model- and task-dependent regions of effective communication in conventional Transformers, contrasting with Ouro's broad compatibility and robustness to sender depth across all four tasks. Message gain and recovery matrices corroborate this observation (Appendix~\ref{app:interface_compatibility}).

These results suggest that communication compatibility
in conventional Transformers is a property of specific
layer combinations, whereas in directly recurrent
Transformers, it is a property of the native recurrent
interface itself.

\begin{table*}[t]
    \centering
    \caption{
        Cross-depth communication under controlled receiver configurations on RACE (confirmation set). All metrics in pp. Suffix-compute matching approximates matrix-multiplication costs, not total sender–receiver computation.
    }
    \label{tab:controlled_robustness}
    \small
    \setlength{\tabcolsep}{5pt}
    \begin{tabular}{llrrrr}
        \toprule
        Configuration & Model
        & $\overline{G}\uparrow$
        & $G_{\min}\uparrow$
        & $\sigma_G\downarrow$
        & $\Delta_G\downarrow$ \\
        \midrule
        Natural computation
        & Ouro-1.4B & 26.27 & 24.61 & 1.42 & 3.91 \\
        & Qwen3-1.7B & 13.77 & -2.34 & 13.74 & 31.25 \\
        \midrule
        Matched post-injection blocks
        & Ouro-1.4B & 1.56 & 1.17 & 0.48 & 1.17 \\
        & Qwen3-1.7B & 13.77 & -2.34 & 13.74 & 31.25 \\
        \midrule
        Similar mean message gain
        & Ouro-1.4B & 16.02 & 12.89 & 1.97 & 5.47 \\
        & Qwen3-1.7B & 13.77 & -2.34 & 13.74 & 31.25 \\
        \midrule
        Matched suffix-compute proxy
        & Ouro-1.4B & 14.06 & 12.50 & 1.14 & 3.13 \\
        & Qwen3-1.7B & 15.43 & 0.39 & 13.26 & 30.47 \\
        \bottomrule
    \end{tabular}
    
    \vspace{-8pt}
    
\end{table*}

\paragraph{Controlling receiver computation.}
We compare Ouro-1.4B and Qwen3-1.7B under three controls: matched post-injection block counts, similar mean message gains selected on development data, and approximately matched receiver-suffix matrix-multiplication costs (Table~\ref{tab:controlled_robustness}).

Under approximate suffix-compute matching, Ouro and Qwen achieve similar mean gains ($14.06$ vs.\ $15.43$~pp), but markedly different cross-depth standard deviations ($1.14$ vs.\ $13.26$~pp; paired difference: $-12.12$~pp, $95\%$ CI
$[-15.67,-8.32]$) and worst-depth gains ($12.50$ vs.\ $0.39$~pp).

Matching post-injection block counts at the original total depths reduces Ouro's mean gain to $1.56$~pp, indicating that effective communication still requires sufficient receiver computation.
Nevertheless, Ouro's robustness advantage persists under similar communication effectiveness and approximately matched suffix computation.

\paragraph{Fixed versus depth-specific interfaces.}
For both Ouro models, depth-specific interface selection on development data yields the same boundary as shared-interface selection. For conventional Transformers, depth-specific selection does not eliminate depth sensitivity.

Using an adapted StateBridge operator
\cite{peng2026statebridge}, depth-specific alignment improves Qwen3-1.7B's worst-depth gain from $-2.34$ to $8.20$~pp.
In contrast, Ouro-1.4B achieves $24.61$~pp natively versus $11.72$~pp with alignment, favoring its shared native interface. Additional interface-selection and alignment results
appear in Appendix~\ref{app:interface_compatibility}.


\paragraph{Beyond the default recurrence depth.}
We extend sender computation from the default four iterations to 12, keeping the receiver interface and computation budget fixed.

\begin{figure}[t]
    \centering
    \includegraphics[width=0.88\columnwidth]
        {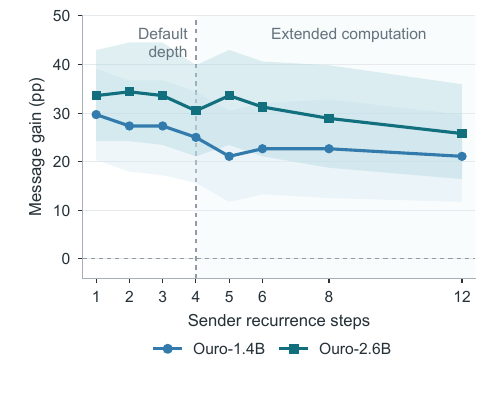}
    \vspace{-20pt}
    \caption{
        Native communication up to 12 sender iterations on 128 RACE questions, with a fixed receiver configuration. Shaded regions indicate $95\%$ confidence
        intervals.
    }
    \label{fig:depth_extension}
    \vspace{-8pt}
\end{figure}

From the first to the twelfth iteration, message gains decrease from $29.69$ to $21.09$~pp for Ouro-1.4B and from $33.59$ to $25.78$~pp for Ouro-2.6B, but remain substantial throughout the evaluated range (Figure~\ref{fig:depth_extension}).

\subsection{Architectural Properties of Native Communication}
\label{sec:architectural_properties}

\paragraph{Independent architectural replication.}
OrbitLM, an independently trained directly recurrent model, replicates Ouro's depth robustness. On RACE, it achieves a mean message gain of
$30.86$~pp with a cross-depth range of $1.17$~pp. On MCTest, its mean accuracy reaches
$97.07\%$ versus
$96.09\%$ with full text, with a message-gain range of $0.39$~pp.
It also achieves perfect accuracy across all four iterations on the controlled digit mapping task.

\begin{figure}[t]
    \centering
    \includegraphics[width=0.9\columnwidth]
        {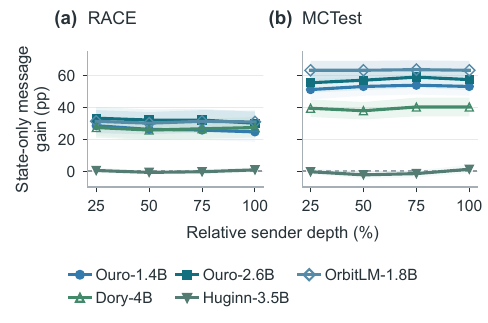}

    \vspace{-6pt}
        
    \caption{
        State-only communication across recurrent interface designs. Receivers retain their own input anchors, where applicable. Shaded regions indicate $95\%$ confidence
        intervals.
    }
    \label{fig:architecture_communication}
    \vspace{-8pt}
\end{figure}

\paragraph{Communication across recurrent interface designs.}
Under state-only transfer (Figure~\ref{fig:architecture_communication}), Dory's additive recurrence supports stable communication, achieving a mean gain of $26.76$~pp and a cross-depth standard deviation of $0.65$~pp on RACE. In contrast, Huginn's projective recurrence yields mean gains of $0.00$~pp on RACE and $-0.78$~pp on MCTest ($95\%$ CIs $[-0.98,1.07]$
and $[-2.15,0.39]$, respectively).
Despite low cross-depth variation in both models, their communication effectiveness differs substantially.

\paragraph{Dynamic states and input anchors.}
We disentangle the communication contributions of dynamic states and input anchors through separate and joint transfer.

Let $(H_A,a_A)$ and $(H_B,a_B)$ denote the sender's and receiver's state–anchor pairs. We compare state-only $(H_A,a_B)$, anchor-only \((H_B,a_A)\), and joint transfer $(H_A,a_A)$. Conditional contributions are isolated by shuffling one component while keeping the other correct.

As shown in Table~\ref{tab:state_anchor}, in Dory, joint transfer improves upon either component alone.
Even with the correct anchor available, dynamic states contribute conditional gains of $11.82$~pp and $13.57$~pp
on RACE and MCTest, respectively. Huginn instead relies primarily on its input anchor, which provides substantial gains both independently and conditionally, while its conditional state gains remain near zero ($0.59$~pp and $-0.78$~pp).

These contrasting roles suggest that recurrent state reuse is an important architectural dimension of native communication.

\begin{table}[t]
    \centering
    \caption{
        Communication contributions of dynamic states and input anchors. Mean message gains (pp) across recurrent depths. Conditional gains shuffle the indicated component while keeping the other correct.
    }
    \label{tab:state_anchor}
    \small
    \setlength{\tabcolsep}{3pt}
    \begin{tabular}{lrrrr}
        \toprule
        & \multicolumn{2}{c}{RACE}
        & \multicolumn{2}{c}{MCTest} \\
        \cmidrule(lr){2-3}
        \cmidrule(lr){4-5}
        Condition
        & Dory & Huginn
        & Dory & Huginn \\
        \midrule
        State only
        & 26.76 & 0.00 & 39.45 & -0.78 \\
        Anchor only
        & 11.72 & 18.36 & 24.61 & 36.72 \\
        State + Anchor
        & 33.40 & 20.61 & 50.29 & 38.57 \\
        State $\mid$ Anchor
        & 11.82 & 0.59 & 13.57 & -0.78 \\
        Anchor $\mid$ State
        & 23.63 & 20.02 & 44.24 & 38.77 \\
        \bottomrule
    \end{tabular}
    \vspace{-4pt}
\end{table}

\begin{table}[t]
\centering
\caption{Multi-sender communication on 256 RACE questions.
$(s_1,s_2)$ denotes depths (quartile indices for Qwen). Random independently samples sender depths. Entries report accuracy (\%) / message gain (pp); summary statistics span five configurations.}
\label{tab:multisender}
\small
\setlength{\tabcolsep}{3pt}
\begin{tabular}{lccc}
\toprule
 & Ouro-1.4B & Ouro-2.6B & Qwen-1.7B \\
\midrule
Full Text  & 88.28 & 91.41 & 83.98 \\
No Message & 57.81 & 60.55 & 59.38 \\
\midrule
$(1,1)$ & 82.03 / 26.95 & 91.41 / 32.42 & 78.91 / 26.17 \\
$(4,4)$ & 80.47 / 24.22 & 90.23 / 33.59 & 27.34 / 3.13 \\
$(1,4)$ & 83.59 / 27.73 & 90.23 / 32.81 & 27.73 / 2.73 \\
$(4,1)$ & 83.20 / 27.73 & 90.63 / 32.03 & 24.61 / 1.17 \\
Random  & 81.25 / 26.56 & 91.02 / 33.20 & 51.56 / 14.06 \\
\midrule
$\bar{G}\uparrow$ 
    & 26.64 & \textbf{32.81} & 9.45 \\
$G_{\min}\uparrow$ 
    & 24.22 & \textbf{32.03} & 1.17 \\
$\sigma_G\downarrow$ 
    & 1.29 & \textbf{0.55} & 9.53 \\
$\Delta_G\downarrow$ 
    & 3.52 & \textbf{1.56} & 25.00 \\
\bottomrule
\end{tabular}
\vspace{-12pt}
\end{table}

\paragraph{The role of recurrent boundaries.}
Communication compatibility varies across internal layers. On the controlled mapping task, Ouro-1.4B's native recurrent boundaries outperform other internal phases by $26.17$~pp in mean message gain, an advantage partly attributable to native boundary normalization. Detailed phase-wise and normalization analyses
appear in Appendix~\ref{app:architectural_analysis}.

\begin{table*}[t]
    \centering
    \caption{
        Reasoning accuracy (\%) on ARC-C and GSM8K.
        Each configuration contains 64 evaluation questions.
        Bold indicates the best performance for each model
        and task.
    }
    \vspace{-1pt}
    \label{tab:reasoning_performance}
    \small
    \setlength{\tabcolsep}{4pt}
    \begin{tabular*}{0.8\textwidth}{
        @{\extracolsep{\fill}}llrrrrrr@{}
    }
        \toprule
        Model & Task
        & Single & TextMAS & LatentMAS
        & StateBridge & NLC-Gen. & NLC-Direct \\
        \midrule
        \multirow{2}{*}{Qwen3-4B}
        & ARC-C
        & 84.38 & \textbf{93.75} & 89.06
        & 90.63 & -- & -- \\
        & GSM8K
        & 87.50 & \textbf{92.19} & 89.06
        & 90.63 & -- & -- \\
        \midrule
        \multirow{2}{*}{Ouro-2.6B-Thinking}
        & ARC-C
        & 89.06 & 93.75 & 90.63
        & 93.75 & \textbf{95.31} & 90.63 \\
        & GSM8K
        & 96.88 & 96.88 & 96.88
        & 96.88 & \textbf{98.44} & 96.88 \\
        \bottomrule
    \end{tabular*}
    \vspace{-2pt}
\end{table*}

\begin{table*}[t]
    \centering
    \caption{
        Resource costs of collaborative reasoning with
        Ouro-2.6B-Thinking.
        Tokens and payload are averaged per question,
        while GPU hours are accumulated over 64 questions.
        All methods use the same GPU configuration.
        Bold indicates the lowest cost.
    }
    \vspace{-1pt}
    \label{tab:reasoning_costs}
    \small
    \setlength{\tabcolsep}{4pt}
    \begin{tabular*}{0.8\textwidth}{
        @{\extracolsep{\fill}}llrrrrrr@{}
    }
        \toprule
        Task & Metric
        & Single & TextMAS & LatentMAS
        & StateBridge & NLC-Gen. & NLC-Direct \\
        \midrule
        \multirow{3}{*}{ARC-C}
        & Tokens $\downarrow$
        & 573.5 & 2825.6 & 506.7
        & 2636.8 & 2616.0 & \textbf{498.8} \\
        & GPU hours $\downarrow$
        & \textbf{1.429} & 8.357 & 1.957
        & 7.463 & 7.425 & 1.487 \\
        & Payload $\downarrow$
        & \textbf{0} & 21.58 KiB & 1.880 GiB
        & 768 KiB & 768 KiB & 768 KiB \\
        \midrule
        \multirow{3}{*}{GSM8K}
        & Tokens $\downarrow$
        & 590.5 & 2738.6 & \textbf{445.6}
        & 2842.7 & 2756.6 & 541.6 \\
        & GPU hours $\downarrow$
        & 1.634 & 7.748 & 1.594
        & 8.212 & 7.831 & \textbf{1.536} \\
        & Payload $\downarrow$
        & \textbf{0} & 15.21 KiB & 1.826 GiB
        & 768 KiB & 764.88 KiB & 768 KiB \\
        \bottomrule
    \end{tabular*}
    \vspace{-8pt}
\end{table*}

\subsection{Multi-Sender Communication}

To test collaboration under independently allocated computation depths, two senders communicate separate passage segments to a common receiver through a fixed interface on 256 RACE questions.

As shown in Table~\ref{tab:multisender}, both Ouro models maintain effective communication across all evaluated depth combinations. With randomized sender depths, Ouro-2.6B achieves $91.02\%$ accuracy versus $91.41\%$ with full text. Across depth configurations, its message-gain standard deviation is $0.55$~pp versus $9.53$~pp for Qwen3-1.7B.

Across all depth combinations, both Ouro models outperform conditions with either message shuffled or omitted
($95\%$ paired CIs for accuracy differences exclude zero).
In contrast, adding a deep-layer message to the shallower message reduces Qwen's accuracy by
$37.50$ and $42.97$~pp in the two mixed-depth configurations.
Native interfaces thus enable multi-sender collaboration without requiring senders to coordinate their computation depths.

\subsection{Reasoning Performance and Efficiency}
\label{sec:reasoning_benchmarks}

\paragraph{Benchmark comparison.}
We compare single-model reasoning, TextMAS, LatentMAS
\cite{zou2026latentmas}, and StateBridge
\cite{peng2026statebridge} on ARC-C and GSM8K \citep{clark2018arc,cobbe2021training} using Qwen3-4B and Ouro-2.6B-Thinking.
We examine two forms of native communication:
NLC-Direct directly transfers states produced by
recurrent computation, while NLC-Generated
transfers recurrent states derived from explicit
reasoning.
Tables~\ref{tab:reasoning_performance}
and~\ref{tab:reasoning_costs} report performance and costs, respectively.

\paragraph{Collaboration without additional generation.}
Model collaboration typically trades additional
computation for improved performance.
Remarkably, NLC-Direct improves overall reasoning
accuracy while generating 10.62\% fewer tokens
than single-model reasoning, without increasing
GPU time.
It also matches LatentMAS in overall accuracy
with 14.87\% less GPU time and over three orders
of magnitude less communication payload.
Sharing internal computation can thus reduce, rather than increase, total token generation in collaborative reasoning.

\begin{figure}[t]
    \centering
    \includegraphics[width=0.94\columnwidth]
        {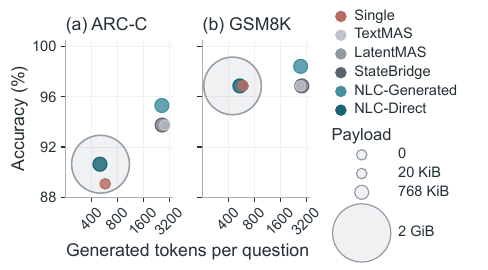}
    \vspace{-6pt}
    \caption{
        Reasoning performance–efficiency trade-offs on ARC-C and GSM8K with Ouro-2.6B-Thinking. Token counts and payload-encoding bubble radii are logarithmically scaled.
    }
    \label{fig:reasoning_pareto}
    \vspace{-8pt}
\end{figure}

\paragraph{Performance--efficiency trade-off.}
With explicit reasoning, NLC-Generated achieves
the highest accuracy on both benchmarks while
generating fewer tokens overall than TextMAS
and StateBridge.
As shown in Figure~\ref{fig:reasoning_pareto},
both forms of native communication lie on the Pareto frontier on both benchmarks, jointly considering accuracy, token generation, and communication payload.

\section{Discussion}

In suitable looped Transformers, native latent communication unifies internal computation and inter-instance communication through a shared interface. Sharing internal computation rather than merely its generated outputs opens new possibilities for efficient collaboration. This intrinsic capability may make looped Transformers a key architecture for future multi-agent systems. These findings open new directions for architectural design and native communication across heterogeneous models and larger collaborative systems.

\section{Conclusion}

Latent communication need not always be explicitly constructed; it may already exist within a model's computational architecture. We uncover native latent communication in looped Transformers, demonstrate its effectiveness, cross-depth compatibility, and advantages in collaborative reasoning, and characterize its relationship with recurrent interface design. Our findings suggest that, in suitable recurrent architectures, the very interface through which a model continues its own computation can also serve as its interface for communication with other instances.




\section*{AI Use Statement}

Generative AI tools were used to assist with research
methodology, literature search and summarization,
experimental design and analysis, code implementation
and debugging, manuscript preparation, and figure
refinement. The author independently reviewed
AI-assisted suggestions, verified references against
original sources, tested AI-assisted implementations,
and checked reported results against experimental
outputs. All methodological decisions and scientific
claims were made by the author, who takes full
responsibility for the final content of this work.






\bibliography{example_paper}
\bibliographystyle{icml2027}

\newpage
\appendix
\onecolumn

\section{Additional Experimental Results}
\label{app:additional_results}

\subsection{Open-Ended Question Answering}
\label{app:open_ended_qa}

To examine native communication in multi-hop reasoning
and long-context settings, we conduct exploratory
two-sender experiments on HotpotQA and QASPER
using Ouro-1.4B, with 32 questions per task.
Messages are injected after the receiver's first
iteration, with a fixed budget of four iterations.

\begin{table*}[t]
    \centering
    \caption{
        Multi-sender communication on HotpotQA
        and QASPER.
        F1 scores are reported on a 0--100 scale
        and message gains in points.
        Brackets denote 95\% confidence intervals.
    }
    \label{tab:open_ended_qa}
    \small
    \setlength{\tabcolsep}{6pt}
    \begin{tabular}{lcrrc}
        \toprule
        Task
        & Sender Depth
        & Correct F1
        & Shuffled F1
        & Gain [95\% CI] \\
        \midrule
        \multirow{3}{*}{HotpotQA}
        & 1 & 23.61 & 3.34 & 20.27 [9.20, 33.08] \\
        & 2 & 21.75 & 4.09 & 17.66 [6.83, 30.62] \\
        & 4 & 17.90 & 3.55 & 14.34 [7.00, 23.01] \\
        \midrule
        \multirow{3}{*}{QASPER}
        & 1 & 37.48 & 13.25 & 24.23 [12.63, 37.53] \\
        & 2 & 39.43 & 13.99 & 25.44 [12.62, 39.95] \\
        & 4 & 33.95 & 16.73 & 17.23 [6.81, 29.63] \\
        \bottomrule
    \end{tabular}
\end{table*}

As shown in Table~\ref{tab:open_ended_qa},
correct messages yield positive F1 gains at all
evaluated depths, with all 95\% confidence intervals
excluding zero.
These results extend the evidence for native
multi-sender communication to open-ended
question answering.

\section{Communication Interface Compatibility}
\label{app:interface_compatibility}

\begin{figure*}[t]
    \centering
    \includegraphics[width=0.85\textwidth]
        {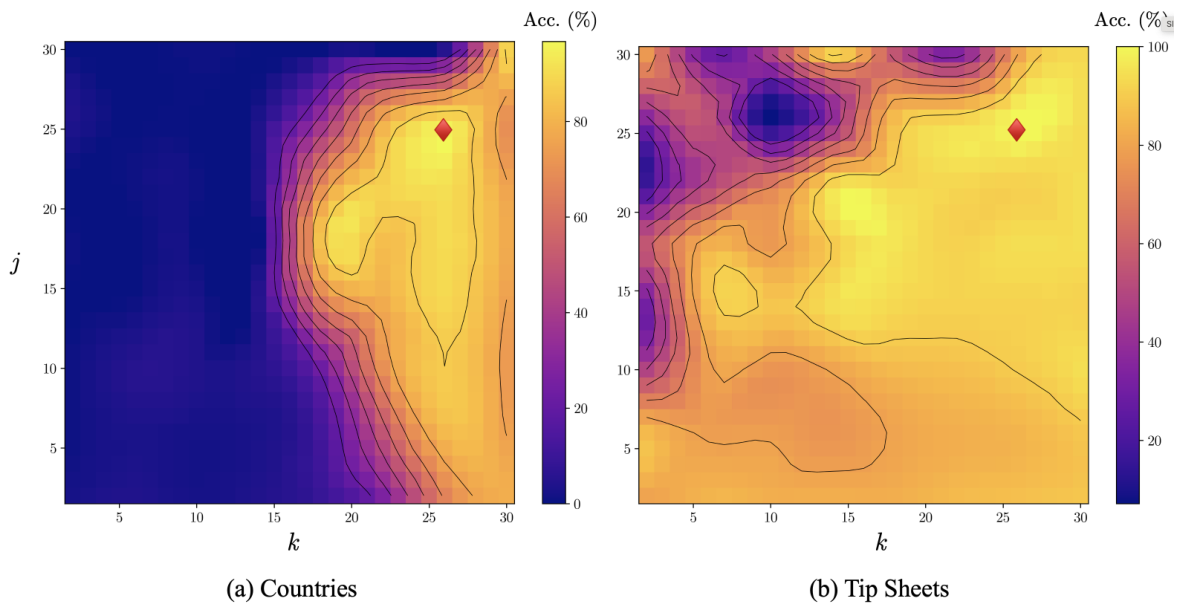}
    \caption{
        Task-dependent communication compatibility
        in Activation Communication.
        Reproduced from Figure 2 of
        \citet{ramesh2025activation},
        arXiv:2501.14082v2, under
        \href{https://creativecommons.org/licenses/by/4.0/}
        {CC BY 4.0}.
    }
    \label{fig:ac_original}
\end{figure*}

Activation Communication \cite{ramesh2025activation}
identifies effective communication interfaces by
sweeping 900 sender--receiver layer combinations.
As shown in Figure~\ref{fig:ac_original},
effective communication regions vary across tasks.
Although empirical search identifies effective layer
pairs, communication compatibility remains model-
and task-dependent rather than being provided by
a common architectural interface.

\begin{figure*}[!t]
    \centering
    \includegraphics[width=0.96\textwidth]
        {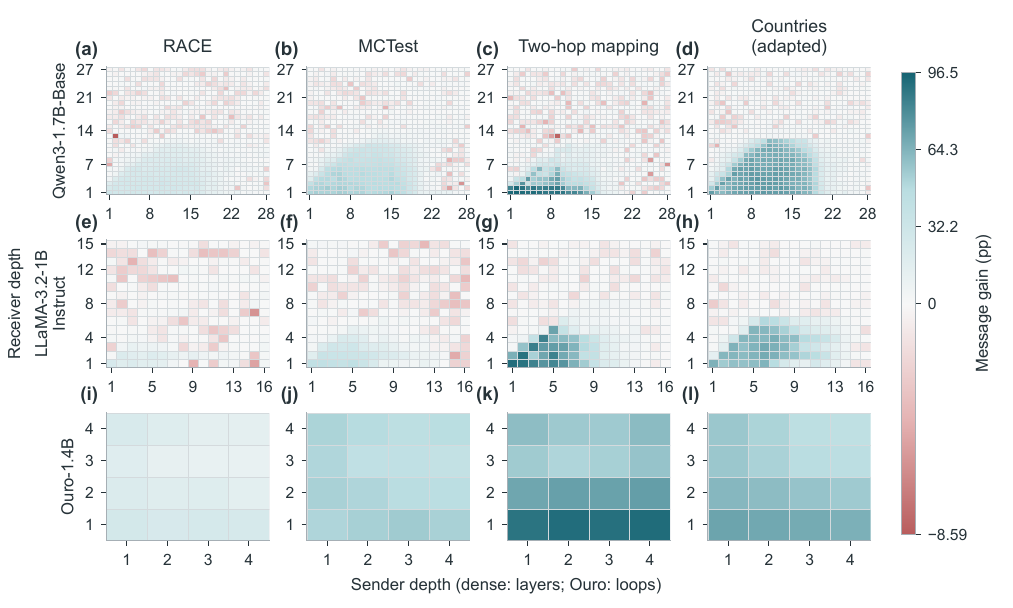}
    \caption{
        Message gain across models, tasks, and
        computation depths.
    }
    \label{fig:layer_compatibility_gain}

    \vspace{6pt}

    \includegraphics[width=0.96\textwidth]
        {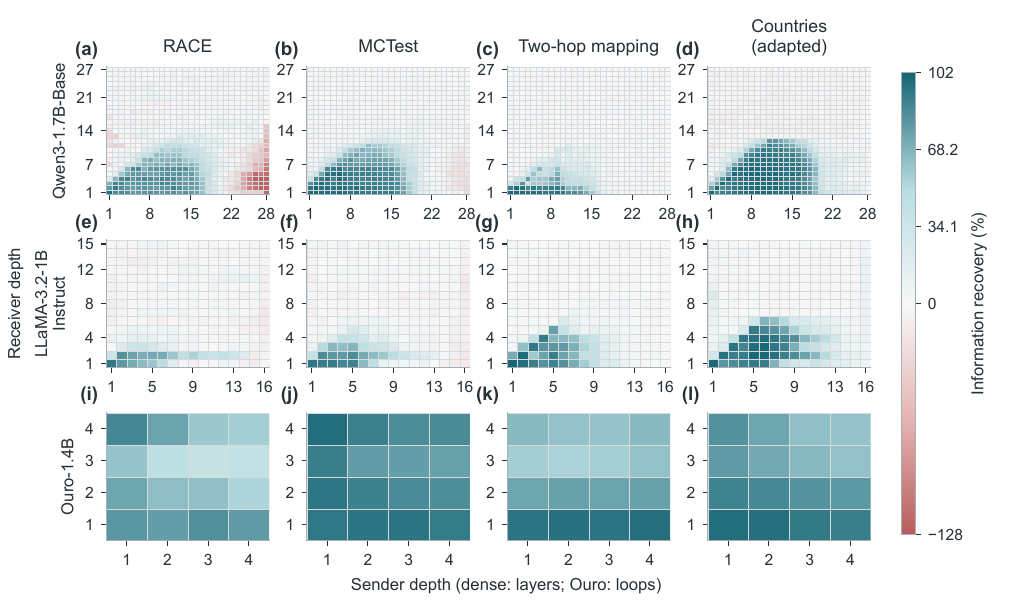}
    \caption{
        Information recovery across models, tasks,
        and computation depths.
    }
    \label{fig:layer_compatibility_recovery}
\end{figure*}

In contrast, Figure~\ref{fig:layer_compatibility}
demonstrates broad compatibility across native
recurrent boundaries.
Figures~\ref{fig:layer_compatibility_gain}
and~\ref{fig:layer_compatibility_recovery}
further report message gain and information recovery
over the same depth combinations.
Both metrics corroborate the localized compatibility
of conventional Transformers and the broad
cross-depth compatibility of Ouro across tasks.

Countries is reconstructed following the task
definition of \citet{ramesh2025activation}
and evaluated in a multiple-choice format.
Tip Sheets is excluded from the depth sweep
due to limited full-text performance of the
evaluated conventional models.

\paragraph{Interface selection.}
We select fixed receiver interfaces on 64 development
questions per task by maximizing mean message gain
across sender depths, and evaluate on 256 held-out
questions.
As shown in Table~\ref{tab:interface_selection},
the selected Ouro interface coincides with the first
native recurrent boundary on all four tasks,
yielding no benefit from additional interface search.

\begin{table}[!htbp]
    \centering
    \small
    \caption{
        Selected receiver depths and Ouro's mean
        message gain (pp) with 95\% CIs.
        Ouro performs three recurrent iterations
        after injection.
    }
    \label{tab:interface_selection}
    \begin{tabular}{lcccr}
        \toprule
        Task & Qwen & LLaMA & Ouro
        & Ouro Gain [95\% CI] \\
        \midrule
        RACE
        & 1 & 2 & 1 & 26.37 [20.99, 32.03] \\
        MCTest
        & 1 & 2 & 1 & 53.32 [47.75, 59.08] \\
        Two-hop Mapping
        & 1 & 1 & 1 & 92.29 [88.09, 95.80] \\
        Countries
        & 1 & 2 & 1 & 68.85 [63.28, 74.41] \\
        \bottomrule
    \end{tabular}
\end{table}

\paragraph{Representation alignment.}
Table~\ref{tab:alignment_results} compares direct
state transfer with adapted StateBridge alignment
on RACE.
Depth-specific alignment improves Qwen's worst-depth
gain, whereas Ouro's native interface outperforms
both alignment variants in mean and worst-depth gain.

\begin{table}[!htbp]
    \centering
    \small
    \caption{
        Representation alignment on 256 RACE questions,
        aggregated over four sender depths.
        The adapted StateBridge operator injects aligned
        states into the input embedding space, while direct
        transfer uses a fixed internal interface.
        Fixed alignment is fitted at the fourth sender depth;
        depth-specific alignment is fitted separately at
        each depth. All mappings are fitted on development
        data and frozen during evaluation.
    }
    \label{tab:alignment_results}
    \begin{tabular}{llrrr}
        \toprule
        Model & Method & Acc. (\%)
        & $\overline{G}$ [95\% CI]
        & $G_{\min}$ \\
        \midrule
        \multirow{3}{*}{Ouro-1.4B}
        & Native
        & \textbf{82.32}
        & \textbf{26.27 [20.61, 32.32]}
        & \textbf{24.61} \\
        & Fixed alignment
        & 65.43 & 10.74 [5.56, 15.92] & 3.91 \\
        & Depth-specific alignment
        & 69.82 & 16.60 [10.25, 22.95] & 11.72 \\
        \midrule
        \multirow{3}{*}{Qwen3-1.7B}
        & Direct transfer
        & 59.28 & \textbf{13.77 [10.25, 17.48]} & $-2.34$ \\
        & Fixed alignment
        & 59.18 & 4.10 [1.76, 6.45] & 1.17 \\
        & Depth-specific alignment
        & \textbf{66.50}
        & 13.38 [8.20, 18.55]
        & \textbf{8.20} \\
        \bottomrule
    \end{tabular}
\end{table}

\section{Additional Architectural Analysis}
\label{app:architectural_analysis}

We evaluate Ouro-1.4B on 128 held-out mapping
questions from 32 receiver-context families.
Sender states are sampled every six layers across
four 24-layer recurrences. The receiver accepts
messages after its third recurrence and performs
one further recurrence.
We compare native states, pre-normalization
residuals, and residuals transformed by the
model's learned RMSNorm at every sampled depth.

\begin{table*}[t]
    \centering
    \small
    \caption{
        Mean message gain (pp) at recurrent boundaries
        (layers 24, 48, 72, 96) and internal stages
        (offsets 6, 12, 18).
        Intervals denote paired family-bootstrap
        95\% CIs.
    }
    \label{tab:boundary_analysis}
    \begin{tabular}{lrrc}
        \toprule
        State treatment
        & Boundary
        & Internal
        & Difference [95\% CI] \\
        \midrule
        Native
        & 31.64 & 5.47 & 26.17 [18.62, 33.98] \\
        Raw residual
        & 0.78 & 5.47 & $-4.69$ [$-8.53$, $-1.30$] \\
        All-stage RMSNorm
        & 31.64 & 7.94 & 23.70 [16.14, 32.10] \\
        \bottomrule
    \end{tabular}
\end{table*}

As shown in Table~\ref{tab:boundary_analysis},
native recurrent boundaries outperform internal
stages by 26.17 pp.
Removing boundary normalization eliminates this
advantage, while applying RMSNorm uniformly
retains a 23.70 pp difference.
Normalization thus contributes to, but does not
fully explain, the communication advantage of
native recurrent boundaries.

\section{Collaborative Reasoning Details}
\label{app:collaborative_reasoning}

\paragraph{Experimental setup.}
Using a fixed random seed, we sample 64 questions
each from the ARC-C validation set and GSM8K
training set, excluding overlap with the test sets.
All methods use identical samples and default model
chat templates.
Collaborative methods follow a four-role
Planner--Critic--Refiner--Judger pipeline.
Inference uses BF16, with up to 2048 new tokens
per generating role.

\paragraph{Communication methods.}
TextMAS exchanges accumulated textual histories.
LatentMAS retains its official executor, 40 aligned
latent steps, and accumulated KV caches, with an
Ouro adapter exposing native hidden states and
maintaining loop-specific caches.
StateBridge retains adaptive alignment and embedding
injection, with corrections to generation budgets
and output slicing.
NLC-Generated follows StateBridge's generation
pipeline and message selection, replacing alignment
with native state injection after the receiver's
first recurrent iteration.
NLC-Direct extracts states from up to 64 positions
at the end of the original prompt, excluding incoming
message slots; only the Judger generates text.
Both NLC variants use four sender iterations.

\paragraph{Evaluation and resource accounting.}
We use official answer extractors followed by
normalized exact matching, manually correcting
identified extraction errors.
Valid answers are parseable choices or finite
numerical values.
Token counts include all autoregressive outputs
across roles, excluding latent computation steps.
GPU hours sum synchronized per-question inference
times, excluding model loading.
Communication payload sums the UTF-8 text,
state tensors, or accumulated KV caches
transferred across all handoffs.

Table~\ref{tab:valid_answer_rates} reports valid answer
rates, and Table~\ref{tab:qwen_reasoning_costs}
provides resource costs for Qwen3-4B.

\begin{table*}[t]
    \centering
    \caption{
        Valid answer rates (\%) on ARC-C and GSM8K.
    }
    \label{tab:valid_answer_rates}
    \small
    \setlength{\tabcolsep}{4pt}
    \begin{tabular*}{\textwidth}{
        @{\extracolsep{\fill}}llrrrrrr@{}
    }
        \toprule
        Model & Task
        & Single & TextMAS & LatentMAS
        & StateBridge & NLC-Gen. & NLC-Direct \\
        \midrule
        \multirow{2}{*}{Qwen3-4B}
        & ARC-C
        & 87.50 & 100 & 98.44 & 100 & -- & -- \\
        & GSM8K
        & 100 & 100 & 100 & 100 & -- & -- \\
        \midrule
        \multirow{2}{*}{Ouro-2.6B-Thinking}
        & ARC-C
        & 93.75 & 100 & 95.31 & 100 & 96.88 & 95.31 \\
        & GSM8K
        & 100 & 100 & 100 & 100 & 100 & 100 \\
        \bottomrule
    \end{tabular*}
\end{table*}

\begin{table*}[!htbp]
    \centering
    \caption{
        Resource costs with Qwen3-4B.
        Tokens and payload are averaged per question,
        while GPU hours are accumulated over 64 questions.
        Bold indicates the lowest cost.
    }
    \label{tab:qwen_reasoning_costs}
    \small
    \setlength{\tabcolsep}{4pt}
    \begin{tabular*}{\textwidth}{
        @{\extracolsep{\fill}}llrrrr@{}
    }
        \toprule
        Task & Metric
        & Single & TextMAS & LatentMAS & StateBridge \\
        \midrule
        \multirow{3}{*}{ARC-C}
        & Tokens $\downarrow$
        & 959.9 & 2106.1 & \textbf{486.3} & 2385.9 \\
        & GPU hours $\downarrow$
        & 0.667 & 1.530 & \textbf{0.429} & 1.810 \\
        & Payload $\downarrow$
        & \textbf{0} & 16.69 KiB & 178.90 MiB & 958.91 KiB \\
        \midrule
        \multirow{3}{*}{GSM8K}
        & Tokens $\downarrow$
        & 786.9 & 1983.1 & \textbf{509.3} & 2529.8 \\
        & GPU hours $\downarrow$
        & 0.548 & 1.408 & \textbf{0.445} & 1.920 \\
        & Payload $\downarrow$
        & \textbf{0} & 12.33 KiB & 173.08 MiB & 951.80 KiB \\
        \bottomrule
    \end{tabular*}
\end{table*}



\end{document}